\documentclass[conference]{IEEEtran}
\usepackage{iftex}
\ifPDFTeX\usepackage[T1]{fontenc}\usepackage[utf8]{inputenc}
\else\usepackage{fontspec}\fi
\usepackage{amsmath,booktabs,graphicx,tikz,url,microtype}
\usepackage[hidelinks]{hyperref}
\hypersetup{pdftitle={In-Place Updating of Neural Network Weights in NOR Flash Memory Without Erase Operations},pdfauthor={S. M. Mahbub Uddin Ahmed}}
\usetikzlibrary{arrows.meta}
\newcommand{\ours}{InPlace}
\newcommand{\boardabstract}{After each of 24 updates, a digit recognition network with 52{,}608 weights was executed from the updated flash. All 2{,}880 predictions matched those of the server, and decoding the weights increased the inference time by 7\%.}
\newcommand{\boardtext}{To verify that an installed network also operates correctly on the device, we executed it from flash after each of the 24 updates. We used 120 test recordings of the new speaker, with precomputed input features rounded to 8 bits. Table~\ref{tab:run} summarizes the results. All 2{,}880 predictions were identical to those of the server, and no network output differed by more than $10^{-4}$. The accuracy was 97.0\% and 97.3\% for the two series, as in the simulation. Before each update, the previous version achieved 40.4\% and 44.9\% for the new speaker. These values are low because the updates were trained without replay and for one speaker at a time. The previous version had either not been trained for the new speaker or partly forgotten this speaker.

The program reads the weights through the flash cache and decodes one filter at a time. One inference took 31.5\,ms, compared with 29.3\,ms when the same weights were stored as plain 8-bit integers. The two decoders increased the inference time by 2.2\,ms, or 7\%. After each start, the assignment of the decoders is computed once, which takes 16\,ms and requires 6.5\,KB of RAM. Our implementation uses floating-point activations and was not optimized. The relative overhead would be higher in a faster integer implementation.

\begin{table}[t]
\centering
\caption{Inference with the updated network on the ESP32. Accuracies and times are means over 12 updates with 120 recordings each.}
\label{tab:run}
\begin{tabular}{@{}lrr@{}}
\toprule
 & Any weight & 10\% limit\\
\midrule
Accuracy before the update (\%) & 40.4 & 44.9\\
Accuracy after the update (\%) & 97.0 & 97.3\\
Predictions differing from server & 0 of 1{,}440 & 0 of 1{,}440\\
Inference time, two decoders (ms) & 31.5 & 31.5\\
Inference time, plain 8-bit weights (ms) & 29.3 & 29.3\\
\bottomrule
\end{tabular}
\end{table}}

\usepackage{array}
\begin{document}
\title{In-Place Updating of Neural Network Weights\\in NOR Flash Memory Without Erase Operations}
\author{\IEEEauthorblockN{S. M. Mahbub Uddin Ahmed}\IEEEauthorblockA{\textit{Independent Researcher}\\Dhaka, Bangladesh\\sm.mahbub068@gmail.com}}
\maketitle

\begin{abstract}
Neural networks deployed on microcontrollers often need to be updated to remain accurate for new users and new classes. However, a program operation in NOR flash can only clear bits, whereas setting a bit requires a complete 4\,KB block to be erased. Installing a retrained network usually means erasing almost every block of the previous version. In this paper, we propose \ours, a training method in which the server knows the bytes stored on the device and restricts training to weight values that can be reached by clearing bits. At most 10\% of the weights change per update. In addition, a small set of auxiliary parameters is retrained and written to blank flash. We evaluate \ours{} in simulation on networks with 22{,}848 to 277{,}920 weights, with replay of earlier data for all methods. No weight block has to be erased, although the auxiliary parameters still require an occasional erase in a separate area. On the largest network, the mean accuracy over the last 5 of 17 successive updates differs from that of an unconstrained full update by $-0.07$ percentage points (95\% confidence interval $-0.21$ to $+0.06$). On the smaller networks, \ours{} is 0.8 to 1.1 points less accurate. An alternative without weight erases rounds a freely trained update to reachable values and then retrains the auxiliary parameters. On all data seen so far, it differs from \ours{} by at most 0.5 points. Its download is 9\% to 49\% larger if all weights may change. On an ESP32, the installer recovered from 889 incomplete writes, 244 incomplete erases and repeated power loss without an incorrect model. \boardabstract{} Without replay, the accuracy of \ours{} falls behind that of the full update over 50 updates.
\end{abstract}

\section{Introduction}
Neural networks are increasingly deployed on microcontrollers, where they process sensor data locally~\cite{mcunet}. After deployment, these networks often need to be updated, for example to adapt to new users, to recognize additional classes, or to operate in a different environment. In one reported deployment, the model was updated once per day~\cite{minerva}. Since microcontrollers have limited memory and computing power, the network is commonly retrained on a server that holds the training data~\cite{dpu}. The device then has to receive and install the new version, often with little spare memory and sometimes with an unreliable power supply.

The installation is constrained by the properties of NOR flash, in which the weights are usually stored. A program operation can change a bit from 1 to 0. The opposite change is only possible by erasing a complete block, which contains 4\,KB on common serial flash chips. Retraining modifies weights throughout the network, so almost every block contains at least one bit that must be set. In our experiment with the largest network, a full update erased 67 of the 68 weight blocks each time. In addition, an erase destroys the previous content before the new content is written. A safe installation procedure has to keep a copy of the data elsewhere.

Previous work has addressed different parts of this problem. Partial and compressed updates reduce the amount of transmitted data~\cite{dpu,compression}, but a block must still be erased if a single bit in it has to be set. Light Flash Write~\cite{lightflash} shortens the erase operation. FlipBit~\cite{flipbit} avoids many erases by storing an approximate value that can be reached by clearing bits, and it erases a block only when the error becomes too large. However, the approximation is applied to data that has already been computed, and the training process is not aware of it. In our first experiments, rounding a trained update to reachable values without any erase was 7 to 15 points less accurate over 12 updates than training with the constraint. Most of this difference disappears when a small part of the network is retrained after the rounding, as Section~\ref{sec:noerase} shows. Another option is to freeze the network and to write a small retrained part, such as the last layer, to blank flash. In this case, the remaining weights can no longer adapt.

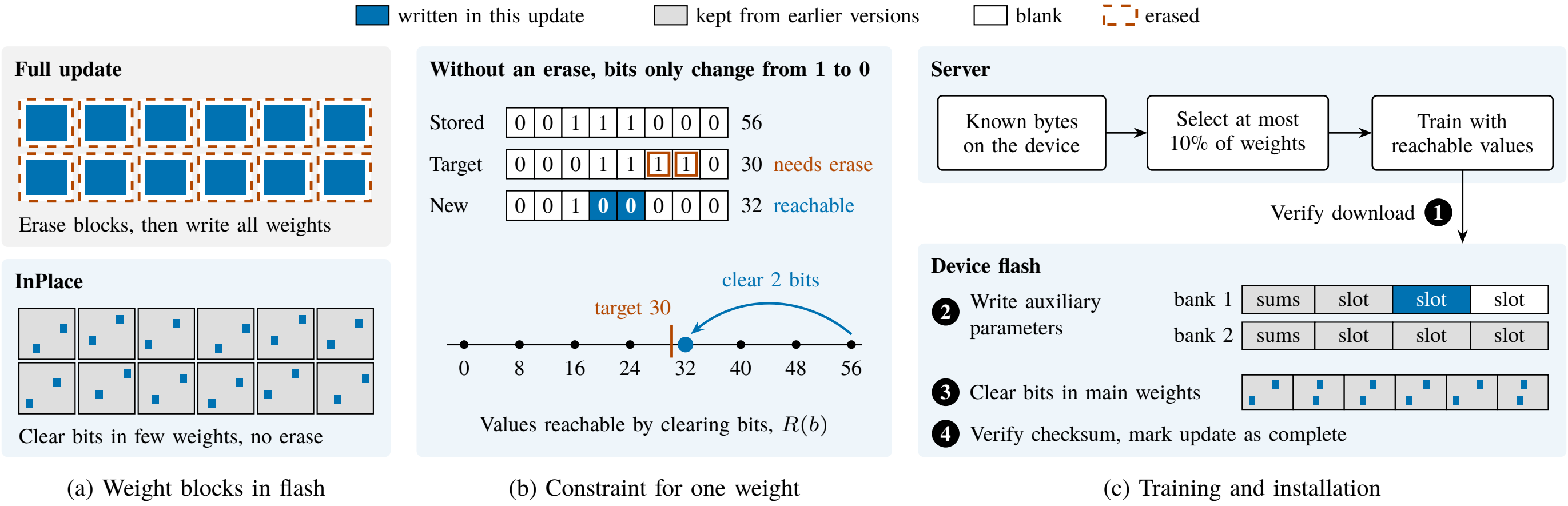
\begin{figure*}[t]
\centering
\begingroup
\definecolor{ovnew}{HTML}{0072B2}%
\definecolor{ovold}{gray}{0.87}%
\definecolor{overa}{HTML}{B34700}%
\definecolor{ovours}{HTML}{EEF5FA}%
\newcommand{\ovsub}[2]{$#1$\raisebox{-0.45ex}{#2}}%
\begin{tikzpicture}[x=1cm,y=1cm,font=\scriptsize,>={Stealth[length=1.6mm]},line width=0.5pt,
  every node/.style={inner sep=0pt,outer sep=0pt},
  bg/.style={rounded corners=2pt,draw=none},
  box/.style={draw,fill=white,rounded corners=1.5pt,align=center,minimum height=0.86cm,inner sep=2pt},
  sub/.style={font=\footnotesize,anchor=base},
  head/.style={font=\scriptsize\bfseries,anchor=base west},
  l/.style={anchor=base west},
  num/.style={circle,fill=black,text=white,font=\scriptsize\bfseries,minimum size=3.2mm},
  cell/.style={draw,line width=0.4pt},
  erased/.style={draw=overa,dashed,line width=0.9pt}]
\path (0,-0.1) rectangle (18.1,5.75);
\foreach \x/\s/\t in {4.1/ovnew/written in this update,7.55/ovold/kept from earlier versions,11.25/white/blank}{
  \draw[cell,fill=\s] (\x,5.45) rectangle ++(0.38,0.22); \node[l] at (\x+0.48,5.48) {\t};}
\draw[erased] (12.75,5.45) rectangle ++(0.38,0.22); \node[l] at (13.23,5.48) {erased};
\fill[bg,black!5] (0,2.88) rectangle (4.5,5.2);
\fill[bg,ovours] (0,0.45) rectangle (4.5,2.74);
\node[head] at (0.15,4.86) {Full update};
\node[head] at (0.15,2.4) {InPlace};
\foreach \r in {0,1}{\foreach \c in {0,...,5}{
  \draw[erased,fill=white] (0.21+0.69*\c,3.41+0.63*\r) rectangle ++(0.61,0.55);
  \fill[ovnew] (0.28+0.69*\c,3.48+0.63*\r) rectangle ++(0.47,0.41);
  \draw[cell,fill=ovold] (0.2+0.69*\c,0.95+0.63*\r) rectangle ++(0.65,0.59);}}
\foreach \r in {0,1}{\foreach \c in {0,...,5}{\foreach \x/\y in {.1/.12,.42/.36}{
  \pgfmathsetmacro\dx{mod(3*\c+2*\r,4)*0.04}\pgfmathsetmacro\dy{mod(5*\c+3*\r,3)*0.05}
  \fill[ovnew] (0.2+0.69*\c+\x+\dx-0.02,0.95+0.63*\r+\y+\dy-0.05) rectangle ++(0.08,0.1);}}}
\node[l] at (0.2,3.06) {Erase blocks, then write all weights};
\node[l] at (0.2,0.61) {Clear bits in few weights, no erase};
\node[sub] at (2.25,0) {(a) Weight blocks in flash};
\fill[bg,ovours] (4.8,0.45) rectangle (10.3,5.2);
\node[head] at (4.95,4.86) {Without an erase, bits only change from 1 to 0};
\foreach \y/\n/\v/\bits in {4.32/Stored/56/{0,0,1,1,1,0,0,0},3.84/Target/30/{0,0,0,1,1,1,1,0},3.36/New/32/{0,0,1,0,0,0,0,0}}{
  \node[l] at (4.95,\y-0.08) {\n};
  \foreach \b [count=\i] in \bits {\draw[cell,fill=white] (5.52+0.32*\i,\y-0.17) rectangle ++(0.32,0.34); \node at (5.68+0.32*\i,\y) {\b};}
  \node[anchor=base east] at (8.8,\y-0.08) {\v};}
\foreach \i in {4,5}{\draw[cell,fill=ovnew] (5.52+0.32*\i,3.19) rectangle ++(0.32,0.34); \node[text=white,font=\scriptsize\bfseries] at (5.68+0.32*\i,3.36) {0};}
\foreach \i in {6,7}{\draw[overa,line width=0.9pt] (5.56+0.32*\i,3.71) rectangle ++(0.24,0.26);}
\node[l,text=overa] at (8.93,3.76) {needs erase};
\node[l,text=ovnew] at (8.93,3.28) {reachable};
\draw (5.15,1.75)--(9.95,1.75);
\foreach \r in {0,8,...,56}{\fill (5.35+0.08*\r,1.75) circle (0.05); \node[anchor=base] at (5.35+0.08*\r,1.4) {\r};}
\draw[overa,line width=0.9pt] (7.75,1.6)--(7.75,1.98); \node[anchor=base,text=overa] at (7.3,2.1) {target 30};
\fill[ovnew] (7.91,1.75) circle (0.09);
\draw[->,ovnew,line width=0.8pt] (9.83,1.87) to[out=140,in=40] (7.97,1.87);
\node[anchor=base,text=ovnew] at (8.9,2.42) {clear 2 bits};
\node[anchor=base] at (7.55,0.75) {Values reachable by clearing bits, $R(b)$};
\node[sub] at (7.55,0) {(b) Constraint for one weight};
\fill[bg,ovours] (10.6,3.62) rectangle (18.1,5.2);
\fill[bg,ovours] (10.6,0.45) rectangle (18.1,2.92);
\node[head] at (10.75,4.86) {Server};
\node[box,text width=1.8cm] (old) at (11.8,4.2) {Known bytes\\on the device};
\node[box,text width=1.95cm] (pick) at (14.3,4.2) {Select at most\\10\% of weights};
\node[box,text width=1.95cm] (train) at (16.9,4.2) {Train with\\reachable values};
\draw[->] (old)--(pick); \draw[->] (pick)--(train);
\draw[->] (16.9,3.77)--(16.9,2.92);
\node[num] at (16.62,3.28) {1}; \node[anchor=base east] at (16.35,3.2) {Verify download};
\node[head] at (10.75,2.58) {Device flash};
\node[num] at (10.92,2.13) {2}; \node[l] at (11.2,2.17) {Write auxiliary}; \node[l] at (11.2,1.87) {parameters};
\foreach \y/\n in {2.27/bank 1,1.85/bank 2}{
  \node[anchor=base east] at (14.25,\y-0.07) {\n};
  \draw[cell,fill=ovold] (14.35,\y-0.16) rectangle ++(0.84,0.32); \node[anchor=base] at (14.77,\y-0.07) {sums};
  \foreach \i in {0,1,2}{\draw[cell,fill=ovold] (15.19+0.9*\i,\y-0.16) rectangle ++(0.9,0.32);}}
\draw[cell,fill=ovnew] (16.09,2.11) rectangle ++(0.9,0.32); \draw[cell,fill=white] (16.99,2.11) rectangle ++(0.9,0.32);
\foreach \x/\y/\c in {15.64/2.27/black,16.54/2.27/white,17.44/2.27/black,15.64/1.85/black,16.54/1.85/black,17.44/1.85/black}{\node[anchor=base,text=\c] at (\x,\y-0.07) {slot};}
\node[num] at (10.92,1.2) {3}; \node[l] at (11.2,1.12) {Clear bits in main weights};
\foreach \c in {0,...,5}{\draw[cell,fill=ovold] (14.35+0.59*\c,1.0) rectangle ++(0.59,0.4);
  \pgfmathsetmacro\dx{mod(3*\c,4)*0.05}\fill[ovnew] (14.43+0.59*\c+\dx,1.05) rectangle ++(0.07,0.1); \fill[ovnew] (14.7+0.59*\c-\dx/2,1.24) rectangle ++(0.07,0.1);}
\node[num] at (10.92,0.72) {4}; \node[l] at (11.2,0.64) {Verify checksum, mark update as complete};
\node[sub] at (14.35,0) {(c) Training and installation};
\end{tikzpicture}%
\endgroup
\caption{Overview of \ours. (a)~A full update erases almost every weight block, whereas \ours{} clears bits in at most 10\% of the weights. (b)~During training, each weight takes the closest value that can be reached by clearing bits. The example byte is taken from one of our updates, and its target value is chosen for illustration. (c)~The auxiliary parameters are trained together with the weights, and the device installs the update in four steps (Section~\ref{sec:installer}). When no blank slot remains, the device erases the other bank and continues there.}
\label{fig:design}
\end{figure*}

In this paper, we propose to include the flash constraint in the training process. The key observation is that the server has produced all previous versions of the network and knows every byte stored on the device. It can determine which values each byte can still take. During training, every forward pass uses the closest of these values, and the optimizer searches for a network that is accurate under this restriction. We refer to this method as \ours. It combines the constrained weights with a small set of auxiliary parameters in blank flash, because the constrained weights alone were not sufficient in our experiments (Section~\ref{sec:failed}). Fig.~\ref{fig:design} gives an overview.

The contributions of this paper are as follows.
\begin{itemize}
\item We present a training method for updates whose main weights are installed by clearing bits only (Section~\ref{sec:method}).
\item We describe an installation procedure that recovers from interrupted write and erase operations (Section~\ref{sec:installer}). We test it on an ESP32 and report how interrupted operations affect the content of the flash chip (Section~\ref{sec:board}).
\item We compare the accuracy with four other update methods on four datasets, including methods derived from FlipBit~\cite{flipbit} and Deep Partial Updating~\cite{dpu}. We defined 29 hypotheses before the final runs and also report the 13 that were not supported and one that remained inconclusive (Section~\ref{sec:eval}).
\end{itemize}

\section{Related Work}
This section reviews previous work in four areas. Table~\ref{tab:related} compares the approaches that are closest to ours.

\begin{table}[t]
\centering
\caption{Comparison with the closest approaches.}
\label{tab:related}
\footnotesize
\begin{tabular}{@{}>{\raggedright}p{21mm}>{\raggedright}p{29mm}>{\raggedright\arraybackslash}p{30mm}@{}}
\toprule
Approach & Main idea & Difference from \ours\\
\midrule
FlipBit~\cite{flipbit} & Stores the closest value that needs no erase & Applied to finished data, not during training\\
Lim et al.~\cite{oneway} & Trains with weight updates in one direction & Analog synapse devices, simulated\\
AppWOM~\cite{appwom} & Write-once codes for training & Phase-change memory with extra cells\\
Deep Partial Updating~\cite{dpu} & Sends a subset of the weights & Does not consider erases\\
Mudrakarta et al.~\cite{patch} & Retrains scales, biases and last layer & Other weights are frozen\\
Kwon and Park~\cite{kwon} & Updates part of the weights in flash & Trains on the device\\
Minerva~\cite{minerva} & Replaces the model through a RAM buffer & New model and code, stored bits not considered\\
\bottomrule
\end{tabular}
\end{table}

\subsection{Writing to Flash Without an Erase}
The idea of reusing memory whose bits can only change in one direction was introduced by Rivest and Shamir~\cite{rivest}, who proposed codes for write-once memory. FlipBit~\cite{flipbit} uses modified flash hardware to approximate new data by the closest value that can be reached without an erase. iFKVS~\cite{ifkvs} uses one-way bit changes to store checkpoints on intermittently powered devices. A patent describes flash updates that perform an erase only if a bit has to be set~\cite{hp}. We adopt the one-way write and the selection of the closest value from this line of work. In contrast to these approaches, we use them as a constraint while a network update is trained, and we compare this with rounding after training.

\subsection{Neural Networks on Constrained Memory Cells}
Similar constraints occur when the weights are stored in emerging memory devices. Lim et al.~\cite{oneway} propose a learning rule for electronic synapse devices in which each weight is the difference of two devices and each device is changed in one direction only until it is reset. AppWOM~\cite{appwom} applies approximate write-once codes to neural network training on phase-change memory. Malhotra and Gupta~\cite{stuckat} consider memory cells that are stuck at a fixed value. They store the closest possible weight and also choose whether to negate a weight or invert its bits, without retraining the network. One of our two decoders (Section~\ref{sec:method}) also relies on inverted bits, but it is assigned before the first version is installed, and the network is trained for the values that remain reachable. These studies address specialized hardware, whereas we consider unmodified NOR flash.

\subsection{Efficient Model Updates}
Several methods reduce the size of a model update. Deep Partial Updating~\cite{dpu} selects a subset of the weights, and we use one of its two selection criteria. Update Compression~\cite{compression} transmits matrix factors. Mudrakarta et al.~\cite{patch} adapt a network by retraining only a small part, such as its scales and biases and optionally the last layer, which is similar to our auxiliary parameters. Wei et al.~\cite{isqed} retrain the network on a server and install the changed weights across power failures. Their device uses ferroelectric memory, which does not require an erase.

Other studies train the network on the device. Kwon and Park~\cite{kwon} update part of the weights in the flash of a microcontroller, and Lin et al.~\cite{lin256} demonstrate training within 256\,KB of memory. Minerva~\cite{minerva} separates the model from the firmware and replaces it by means of a RAM buffer of the size of the model. It can restore the previous model and can also change the code of the network. \ours{} supports neither of these functions.

\subsection{Reliable Firmware Updates}
Incremental firmware updates have been studied extensively~\cite{zephyr}. For energy-harvesting devices, Light Flash Write~\cite{lightflash} shortens erase and write operations. Wei et al.~\cite{isvlsi} erase each changed segment once and continue an interrupted update by transmitting the data again. Both studies include network weights among their test updates. Our installer also continues by receiving the data again. Shaikhanova et al.~\cite{make} install signed model packages on ESP32-family boards. In their power interruption test on one board, 185 of 188 confirmed interruptions ended in an expected version, and in the other three the board did not respond at first, but the previous version was recovered later. Their test is stricter than our experiment with a disconnected cable. Tseng et al.~\cite{powerloss} measured the effect of power loss on NAND flash.

In our search, we found no earlier work that trains a new version of a network so that its main weights can be written over the previous ones in unmodified NOR flash without an erase. The search covered paper indexes and only a small number of patents.

\section{Training Method}\label{sec:method}
\subsection{Reachable Weight Values}
Each weight is stored as one byte. Without an erase, a stored byte $b$ can only be changed to a byte in the set
\begin{equation}
R(b)=\{c : c \wedge b = c\},
\end{equation}
where $\wedge$ denotes the bitwise AND. Let $v$ be the decoder that maps a byte to an integer weight, and let $t$ be the target value of the weight. We select the reachable byte whose value is closest to the target,
\begin{equation}
c^\ast = \arg\min_{c \in R(b)} |v(c)-t| .
\end{equation}
FlipBit defines the same rule as its baseline~\cite{flipbit}. For example, the byte 00111000 in Fig.~\ref{fig:design} represents the value 56. A target of 30 cannot be reached, since it would require a bit to be set. The closest reachable value is 32. In our implementation, the results for all 256 bytes and 255 target values are computed once and stored in a table.

The choice of the decoder determines the direction in which a weight can change. In the common sign-magnitude representation, clearing magnitude bits moves a weight toward zero, and clearing the sign bit makes a negative weight positive. If all weights were stored in this form, their magnitude could only decrease. To avoid this, we use two decoders. For a sign $s$ and a 7-bit magnitude $m$, they are defined as
\begin{equation}
v_0 = s\,m, \qquad v_1 = s\,(127-m).
\end{equation}
Clearing magnitude bits moves a weight toward zero under $v_0$ and away from zero under $v_1$. Before the first version is installed, each weight is assigned to one of the two decoders at random with equal probability. This assignment does not change afterwards. It is generated from a fixed seed, so the device can compute it and does not need to store it in flash.

\subsection{Training Under the Constraint}
The server maintains real-valued weights during training and starts from the bytes that are currently stored on the device. In the forward pass, each weight is replaced by its closest reachable value. This corresponds to quantization-aware training~\cite{jacob} with a different set of permitted values for every weight. In the backward pass, the gradient is passed through the replacement unchanged~\cite{ste}. The training loss then describes a network that the device can install, and weights that can still change are able to compensate for those that cannot.

To limit the download size, at most a fraction $f$ of the $N$ weights may change in one update. The server first performs 10 trial passes over the data. For each weight, it accumulates the estimated reduction of the loss, $-g\,\Delta w$, over all training steps, where $g$ is the gradient and $\Delta w$ is the change of the weight. This estimate corresponds to one of the two criteria combined in~\cite{dpu}. Among the weights whose stored bytes changed, the server selects at most $fN$ weights with the largest positive sums. It then restores the previous weights and trains the network again, while all other weights remain fixed. We use $f=10\%$ unless stated otherwise.

\subsection{Auxiliary Parameters}
In every update, the server also retrains the gain and offset of each channel, the output bias and the last layer. We refer to these values as the \emph{auxiliary parameters} and to all other weights as the \emph{main weights}. The auxiliary parameters amount to about 2\% of the number of weights, or 12\% for the DS-CNN. The networks are described in Section~\ref{sec:eval}. The server transmits them as 8-bit changes with one step size per tensor. The device writes these changes to blank flash, where the constraint does not apply. Each update occupies 5.2\,KB of blank flash for the larger network, 2.9\,KB for the DS-CNN and about 1\,KB for the small ones.

\subsection{Remaining Erase Operations}\label{sec:cost}
The auxiliary parameters of each update occupy one slot of blank flash. When no blank slot remains, the device adds up the stored changes and writes the result (\emph{sums} in Fig.~\ref{fig:design}) to a second area, which has to be erased first. We refer to these two areas as \emph{banks}. For the larger network, a bank with the accumulated values and three slots occupies 9 blocks. This corresponds to 9 erases for every three updates, or 3 erases per update, according to our calculation. The full update requires 67 additional erases per update. Together, the two banks occupy 72\,KB. According to the same calculation, they occupy 40\,KB for the DS-CNN and about 16\,KB for the small networks. For the DS-CNN, this is more than a second copy of its 23\,KB of weights. The method saves flash only if the auxiliary parameters are a small share of the network. A larger number of slots would reduce the number of erases but would require more flash. Since all compared methods store the same auxiliary parameters, these erases are not included in the results below.

\section{Installation Procedure}\label{sec:installer}
\subsection{Installing an Update}
Programming a byte leaves the bitwise AND of the old and the new data in flash. Writing the same update twice has the same effect as writing it once, so the installer can simply repeat an interrupted update. Since the download is not stored in flash, the device must be able to receive the update again.

The device installs an update in four steps.
\begin{enumerate}
\item It verifies the checksum of the download and the version on which the update is based, and it checks that every change only clears bits.
\item It writes the auxiliary parameters to a blank slot, reads them back and marks the slot as valid.
\item It clears the bits in the main weights page by page and reads each page back.
\item It verifies the checksum of all weights and marks the update as complete.
\end{enumerate}
Between the second and the fourth step, the device holds the new auxiliary parameters and only some of the new weights. The accuracy of such partially updated networks is evaluated in Section~\ref{sec:cuts}.

\subsection{Changing Banks}
The change to the other bank consists of three steps. First, the device marks the current bank as \emph{retiring} and accepts no further updates. Second, it erases the other bank and writes the accumulated auxiliary parameters to it. Third, it marks the old bank as \emph{moved}, and the new bank is used from this point on. The bank in use is never erased, so that a complete copy of the auxiliary parameters is available throughout the procedure.

\subsection{Unstable Flash Cells}
An interrupted operation can leave flash cells in an intermediate state, in which a bit may be read as 0 at one time and as 1 at another. A correct checksum after a restart is not sufficient to conclude that the data is stable. The installer therefore rewrites data found after an interruption, does not return to slots before the one in use, and reads a slot 16 times before treating it as blank. Repeated reading makes an incorrect decision unlikely but cannot exclude it.

\subsection{Requirements}
The method requires flash that supports several program operations on a page between erases, and flash encryption must be disabled. It cannot be used with flash that stores error-correcting codes which prevent a second program operation on the same word. Our installer protects the data with checksums only, whereas a practical system would also require a signature. The device cannot return to the previous version of the network.

\section{Accuracy Evaluation}\label{sec:eval}
\subsection{Experimental Setup}
\subsubsection{Networks and datasets}
All networks have 8-bit weights and floating-point activations. The larger network has 277{,}920 weights and recognizes 25 words from the Speech Commands dataset~\cite{speech}. The DS-CNN is the depthwise separable convolutional network for keyword spotting in the MLPerf Tiny benchmark~\cite{mlperftiny}. It has 22{,}848 weights, excluding biases and normalization, when it is used for the same 25 words. We use only this network and its input features (10 cepstral coefficients in 49 frames), so our results are not benchmark scores. The small networks have 46{,}080 to 55{,}104 weights and are trained on three datasets. CSI-HAR~\cite{csihar} contains Wi-Fi signals for 7 activities of 3 people. MotionSense~\cite{motionsense} contains phone motion data for 6 activities, and we use 15 people in each run. The data of three of them are combined to train the initial model. The third dataset contains recordings of 10 spoken digits by 6 speakers~\cite{fsdd}. The larger and the small networks consist of four 1-D convolution layers and one linear layer. In the following, \emph{small networks} refers only to the networks for these three datasets.

\subsubsection{Update sequence}
In the main experiment, the network is first adapted to new users and then extended by new classes. The larger network and the DS-CNN receive 12 updates, each for a group of 20 new speakers, followed by 5 updates that each add one word. The small networks receive 20 updates, each for one user, followed by 3 to 5 updates that add classes. Since their datasets contain few people, the same users occur repeatedly. We evaluate the accuracy for the updates that add classes, because they come last and depend on all earlier updates. We report the accuracy on the test data of the initial model and all updates so far (\emph{all seen}) and on the test data of the latest update (\emph{current}).

\subsubsection{Compared methods}
We compare \ours{} with four methods, all of which retrain the same auxiliary parameters.
\begin{itemize}
\item The \emph{full update} can change every weight to any value.
\item The \emph{auxiliary only} method keeps the main weights fixed.
\item Deep Partial Updating (\emph{DPU})~\cite{dpu} first trains all weights. It then selects 10\% of them by the sum of its two normalized criteria and continues the training of the selected weights. The changed blocks have to be erased.
\item \emph{Rounding} follows the idea of FlipBit~\cite{flipbit}. All weights are trained without the constraint and then replaced by their closest reachable values, so that no erase is required. Afterwards, we retrain the auxiliary parameters for the rounded weights. This second step is not part of FlipBit, which was evaluated on video data and layer outputs and not on weight updates.
\end{itemize}
DPU and rounding are our own implementations and not the programs of the authors. We omit the repeated reinitialization of DPU, which rewrites the complete network. FlipBit uses a hardware approximation of the closest value, whereas we give rounding the exact value and our two decoders. With replay~\cite{replay}, each training batch also contains an equal number of examples from earlier data, which the server has to keep.

\subsubsection{Training}
All methods use the Adam optimizer and batches of 16 examples, to which 16 replayed examples are added. The initial networks are trained for 60 passes, and the quantization step of each layer remains fixed afterwards. Table~\ref{tab:rates} lists the learning rates. For the comparison in Table~\ref{tab:main}, we train every method for 20 passes over the data per update on the larger network and the DS-CNN, including the passes for the selection of the weights and for the second training stage. On the small networks, we train the compared methods for 80 passes and \ours{} for 50, because its settings had been fixed in an earlier experiment. In the earlier experiments (hypotheses 1 to 16), the number of passes after the selection of the weights was the same for all methods, namely 40 for the small networks and 10 for the larger network with replay. Without replay, the larger network was trained for 20 passes on new speakers and for 8 passes on new words. The reported download sizes are those of the actual updates after DEFLATE compression, using the smallest of several encodings.

\begin{table}[t]
\centering
\caption{Learning rates used in Table~\ref{tab:main}, selected on separate seeds.}
\label{tab:rates}
\begin{tabular}{@{}lrrr@{}}
\toprule
 & Larger & DS-CNN & Small\\
\midrule
Main weights, \ours & 0.001 & 0.0003 & 0.003\\
Main weights, rounding and DPU & 0.001 & 0.001 & 0.001\\
Main weights, full update & 0.0003 & 0.0003 & 0.0003\\
Auxiliary parameters, all methods & 0.003 & 0.001 & 0.03\\
\bottomrule
\end{tabular}
\end{table}

\subsubsection{Evaluation protocol}
Before each final run, we recorded the evaluation criteria and the selected settings in version control. The scoring script was also recorded in advance, except for the small networks in hypotheses 1 to 7. Each final run was scored once, except for the correction marked in Table~\ref{tab:claims}. We tuned the settings on separate seeds. From hypothesis 11 on, we tested at least as many settings for the compared methods as for \ours{}. The results in Table~\ref{tab:main} come from seeds that we had not used for the same dataset before. We report 95\% bootstrap confidence intervals over the seeds. A seed determines the data split and the roles of the users. Since different seeds share some of the users, also with the tuning runs, the intervals are probably too narrow.

\subsection{Comparison With Methods That Erase the Weights}
\begin{table}[t]
\centering
\caption{Comparison of update methods, all trained with replay. Accuracy (\%) is averaged over the updates that add classes. Downloads are compressed sizes per update, and erases are erased weight blocks per update sequence.}
\label{tab:main}
\setlength{\tabcolsep}{4pt}
\begin{tabular}{@{}lrrrr@{}}
\toprule
 & All seen & Current & Download & Erases\\
\midrule
\multicolumn{5}{@{}l}{\emph{Larger network, 10 seeds, 17 updates}}\\
\ours, 10\% & 95.8 & 96.3 & 25 KB & 0\\
Rounding & 95.9 & 96.4 & 37 KB & 0\\
Auxiliary only & 94.6 & 95.5 & 4.2 KB & 0\\
DPU, 10\% & 96.1 & 96.4 & 38 KB & 1{,}139\\
Full update & 95.9 & 96.1 & 115 KB & 1{,}139\\
\midrule
\multicolumn{5}{@{}l}{\emph{DS-CNN of MLPerf Tiny, 10 seeds, 17 updates}}\\
\ours, 10\% & 90.8 & 91.9 & 4.45 KB & 0\\
Rounding & 90.3 & 90.5 & 4.84 KB & 0\\
Auxiliary only & 90.3 & 91.9 & 2.54 KB & 0\\
DPU, 10\% & 91.4 & 90.9 & 5.49 KB & 102\\
Full update & 91.5 & 91.5 & 11.4 KB & 102\\
\midrule
\multicolumn{5}{@{}l}{\emph{Three small datasets, 20 seeds, 23 to 25 updates}}\\
\ours, 10\% & 91.8 & 89.3 & 4.4 KB & 0\\
Rounding & 91.8 & 88.6 & 5.2 KB & 0\\
Auxiliary only & 89.7 & 86.4 & 0.8 KB & 0\\
DPU, 10\% & 93.1 & 90.1 & 5.6 KB & 256\\
Full update & 92.9 & 90.1 & 18 KB & 277\\
\bottomrule
\end{tabular}
\end{table}

\begin{figure*}[t]
\centering
\includegraphics[width=\textwidth]{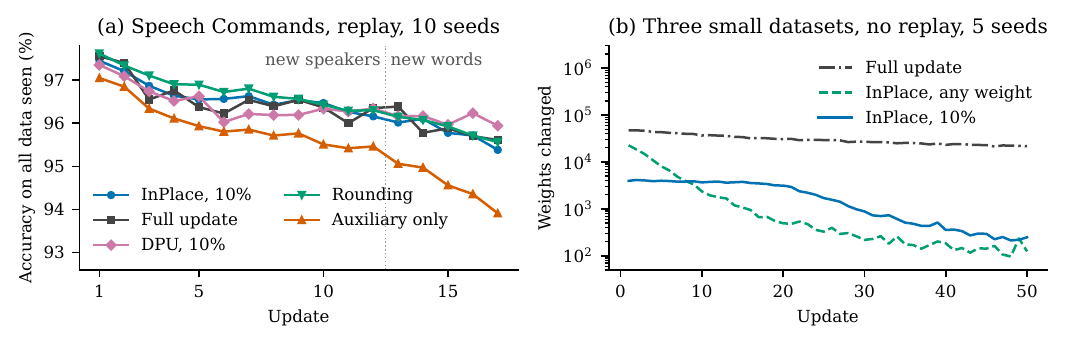}
\caption{(a) Accuracy on all data seen so far after each update of the larger network, with replay. (b) Number of weights changed by each of 50 successive updates of the small networks, without replay. The full update in (b) uses its initial learning rate, before the correction described in Table~\ref{tab:claims}.}
\label{fig:acc}
\end{figure*}

Table~\ref{tab:main} and Fig.~\ref{fig:acc}(a) show the results of the comparison. On the larger network, the accuracy of \ours{} on all seen data is equal to that of the full update within the measurement uncertainty, with a difference of $-0.07$ points ($-0.21$ to $+0.06$). After the last update alone, the difference is $-0.23$ points ($-0.58$ to $+0.09$). On the DS-CNN, it is 0.75 points lower (0.57 to 0.90), whereas it is 0.45 points higher on the current data (0.12 to 0.77). On the small networks, it is 1.11 points lower (0.64 to 1.56).

The result for the small networks depends on the length of the training. In an earlier experiment on other seeds, the full update was trained for 40 passes instead of 80, and the difference was only 0.46 points (0.10 to 0.85). \ours{} meets the limit of one point, which we had defined for that experiment, only when the full update is not trained longer than \ours{} itself.

DPU is more accurate than \ours{} on all three groups of networks, by 0.30 points on the larger network (0.15 to 0.44), 0.66 points on the DS-CNN (0.56 to 0.76) and 1.33 points on the small networks (0.92 to 1.72). On the current data of the DS-CNN, however, \ours{} is 0.97 points more accurate (0.79 to 1.16). DPU erases most weight blocks in each update, although it changes at most 10\% of the weights, because it does not consider in which blocks they are located. In most cases, the methods that erase were slightly more accurate, but they also differ from \ours{} in the training. When \ours{} itself was allowed to erase, its accuracy on the small networks did not change measurably ($+0.10$ points with the constraint, $-0.37$ to $+0.56$). No hypothesis had been defined for this comparison, and \ours{} had already been evaluated on these seeds.

The download of \ours{} is smaller than those of DPU and the full update. It amounts to 66\% to 81\% of the download of DPU. Compared with the full update, it amounts to 25\% on the small networks and 39\% on the DS-CNN. On the larger network, it amounts to 22\% in Table~\ref{tab:main} and to 45\% in the earlier experiment, in which the full update used a lower learning rate and fewer passes and required 55\,KB.

\subsection{Comparison With Methods That Do Not Erase the Weights}\label{sec:noerase}
\subsubsection{Auxiliary parameters only}
Compared with updating only the auxiliary parameters, \ours{} improves the accuracy by 1.23 points on the larger network (1.10 to 1.36) and by 2.08 points on the small networks (1.56 to 2.71). On the DS-CNN, the improvement is only 0.44 points (0.32 to 0.56), and there is none on the current data. The auxiliary parameters have a larger share in this network and can compensate for more of the change. The improvement also has a cost, since the download of \ours{} is about 2 times (DS-CNN) to 6 times (other networks) as large. When a small download is more important than a gain of one to two points in accuracy, updating only the auxiliary parameters may be the better choice.

\subsubsection{Rounding after training}
The second alternative is rounding. Without retraining the auxiliary parameters, it reached 88.2\% in tuning on the small networks, compared with 91.8\% for \ours. With the retraining, the two methods are close. The accuracy of \ours{} minus that of rounding is $-0.09$ points on the larger network ($-0.14$ to $-0.03$), $+0.49$ points on the DS-CNN ($+0.36$ to $+0.61$) and $-0.05$ points on the small networks ($-0.45$ to $+0.38$). In a separate run on the small networks, it was $+0.31$ points ($-0.02$ to $+0.65$). We had expected a difference of at least one point on all seen data, which was not observed on any network. On the current data of the DS-CNN, the difference is larger ($+1.43$ points, $+1.25$ to $+1.62$).

Except on the DS-CNN, it was sufficient to apply the constraint after training the main weights, provided that the auxiliary parameters were then trained for the stored values. The main remaining difference between the two methods is the download, which is 9\% to 49\% larger for rounding, partly because all weights may change. At an equal limit, this advantage of \ours{} is reversed. When rounding was limited to 10\% of the weights on the small networks, its download was 2.1\,KB, about half of that of \ours, and its accuracy was 0.63 points lower (0.16 to 1.09). This version also had an error limit of two quantization steps, as explained below, and erased 10 blocks in 60 sequences. We did not test it on the other two networks.

FlipBit also allows a block to be erased when the rounding error exceeds a limit. With a limit of half a quantization step and at most 10\% changed weights, 46 blocks were erased per sequence on the small networks instead of 277 for the full update. The accuracy of 92.0\% was not measurably different from that of \ours{} (\ours{} minus this method: $-0.18$ points, $-0.54$ to $+0.19$).

\subsubsection{A complete new layer}
One freely retrained layer can also be written to blank flash. Without replay, its accuracy was similar to that of \ours{} (hypothesis 7). This approach keeps the old layer, so that the device could return to the previous version. However, on the larger network it occupies 56\,KB of blank flash per update, compared with 5.2\,KB for \ours.

\subsubsection{A variant with the selection of DPU}
DPU differs from \ours{} in the erase and also in the selection and the training of the weights. To separate these effects, we tested a variant of \ours{} that uses the selection and the two training stages of DPU while all weights remain subject to the constraint. On the small networks with 80 passes, it reached 92.3\% on all seen data with a download of 2.8\,KB and no erase of a weight block. The improvement over \ours{} was $+0.48$ points and not conclusive ($-0.09$ to $+1.00$). Following the rule defined before the run, we kept the original method. The variant remained 0.63 points behind the full update (0.16 to 1.09) and 0.85 points behind DPU (0.37 to 1.36).

\subsection{Results for All Hypotheses}\label{sec:failed}
\begin{table*}[t]
\centering
\caption{Hypotheses defined before the final runs, with differences in percentage points and 95\% confidence intervals. Hypotheses 1 to 7 were tested without replay. In hypotheses 1 to 10, any weight may change. Hypotheses 17 to 29 refer to all seen data with replay and the 10\% limit.}
\label{tab:claims}
\small
\begin{tabular}{@{}rp{74mm}ll@{}}
\toprule
 & Hypothesis about \ours{} (25 to 29: variant with the selection of DPU) & Result & Outcome\\
\midrule
1 & Within 1 point of the full update (small networks / larger network) & $+0.12$ ($-0.25$, $+0.54$)$^\ast$ / $-0.19$ ($-0.37$, $-0.04$) & supported\\
2 & At least 1 point better than auxiliary only (small / larger) & $+1.86$ ($+1.32$, $+2.42$) / $+1.16$ ($+0.97$, $+1.31$) & supported\\
3 & Mean of updates 41 to 50 within 1 point of the full update on 2 of 3 datasets (Wi-Fi, motion, digits) & $-0.6$, $-2.2$, $-1.5$$^\ast$ & \textbf{not supported}\\
4 & New classes after 20 updates, at least 1 point better than auxiliary only & $+2.20$ ($+1.20$, $+3.18$) & supported\\
5 & Better than one full rewrite followed by auxiliary only & $+1.43$ ($+0.67$, $+2.18$) & supported\\
6 & With a full rewrite every 10th update, within 1 point of the full update & $-0.01$ ($-1.00$, $+0.69$)$^\ast$ & \textbf{inconclusive}\\
7 & Within 1 point of sending one complete new layer (small / larger) & $+0.25$ ($-0.17$, $+0.65$) / $+0.36$ ($+0.21$, $+0.51$) & supported\\
\midrule
8 & Best setting of each method, within 1 point of the full update, current & $-0.37$ ($-1.33$, $+0.71$) & \textbf{not supported}\\
9 & As hypothesis 8, for all seen data, with replay & $-0.83$ ($-1.44$, $-0.32$) & \textbf{not supported}\\
10 & At least 1 point better than auxiliary only, current & $+0.38$ ($-0.86$, $+1.79$) & \textbf{not supported}\\
\midrule
11 & Replay, 10\% limit, small networks, within 1 point of the full update, all seen & $-0.46$ ($-0.85$, $-0.10$)$^\ddagger$ & supported\\
12 & \quad at least 1 point better than auxiliary only, all seen & $+2.65$ ($+2.17$, $+3.12$) & supported\\
13 & \quad within 1 point of the full update, current & $-0.04$ ($-0.62$, $+0.49$) & supported\\
14 & Replay, 10\% limit, larger network, within 1 point of the full update, all seen & $+0.07$ ($-0.03$, $+0.19$) & supported\\
15 & \quad at least 1 point better than auxiliary only, all seen & $+1.08$ ($+0.99$, $+1.18$) & supported\\
16 & \quad within 1 point of the full update, current & $+0.16$ ($-0.01$, $+0.33$) & supported\\
\midrule
17 & Small networks, at least 1 point better than rounding & $+0.31$ ($-0.02$, $+0.65$)$^\dagger$ & \textbf{not supported}\\
18 & \quad within 1 point of DPU & $-1.17$ ($-1.73$, $-0.63$)$^\dagger$ & \textbf{not supported}\\
19 & Larger network, at least 1 point better than rounding & $-0.09$ ($-0.14$, $-0.03$) & \textbf{not supported}\\
20 & \quad within 1 point of DPU & $-0.30$ ($-0.44$, $-0.15$) & supported\\
21 & DS-CNN, within 1 point of the full update & $-0.75$ ($-0.90$, $-0.57$) & supported\\
22 & \quad at least 1 point better than auxiliary only & $+0.44$ ($+0.32$, $+0.56$) & \textbf{not supported}\\
23 & \quad at least 1 point better than rounding & $+0.49$ ($+0.36$, $+0.61$) & \textbf{not supported}\\
24 & \quad within 1 point of DPU & $-0.66$ ($-0.76$, $-0.56$) & supported\\
\midrule
25 & Variant, small networks, within 1 point of the full update & $-0.63$ ($-1.09$, $-0.16$) & \textbf{not supported}\\
26 & \quad at least 1 point better than auxiliary only & $+2.56$ ($+2.02$, $+3.11$) & supported\\
27 & \quad better than rounding & $+0.43$ ($-0.07$, $+0.91$) & \textbf{not supported}\\
28 & \quad within 1 point of DPU & $-0.85$ ($-1.36$, $-0.37$) & \textbf{not supported}\\
29 & \quad better than \ours{} & $+0.48$ ($-0.09$, $+1.00$) & \textbf{not supported}\\
\bottomrule
\multicolumn{4}{@{}l}{\footnotesize $^\ast$ Compared with a full update whose learning rate was improved after the final run, on the same seeds.}\\
\multicolumn{4}{@{}l}{\footnotesize Hypotheses 3 and 6 had been supported before this correction.}\\
\multicolumn{4}{@{}l}{\footnotesize For hypothesis 7 on the small networks, \ours{} had already been evaluated on these seeds.}\\
\multicolumn{4}{@{}l}{\footnotesize The complete new layer was tuned on separate seeds.}\\
\multicolumn{4}{@{}l}{\footnotesize $^\dagger$ On the seeds of hypotheses 11 to 13, on which \ours{} had already been evaluated. The compared methods had not.}\\
\multicolumn{4}{@{}l}{\footnotesize $^\ddagger$ Not met against a full update that is trained for 80 passes ($-1.11$, Table~\ref{tab:main}).}
\end{tabular}
\end{table*}

Table~\ref{tab:claims} lists all 29 hypotheses. Fifteen of them were supported, 13 were not supported and one remained inconclusive. ``Within 1 point'' means that the complete confidence interval lies above $-1$ point. ``At least 1 point better'' means that the mean is at least $+1$ point and the interval lies above zero, and ``better'' means only the latter. Hypothesis 3 was defined for the means of the datasets without intervals. Hypothesis 6 is reported as inconclusive because the end of its interval coincides with the limit of $-1$ point. The unsupported hypotheses indicate the conditions under which the method does not perform well.

\subsubsection{Constrained weights without auxiliary parameters}
Our first design changed only 2\% of the weights and kept the gains and offsets fixed. When classes were added, we compared it with the auxiliary only baseline at a similar download size. It was not better on any of the three small datasets, and the baseline was 2.5 points more accurate on the Wi-Fi data and 5.9 points more accurate on the motion data. For this reason, we combined the two approaches. This experiment had its own criterion and was performed before those in Table~\ref{tab:claims}.

\subsubsection{Long update sequences}
Because bits are cleared and never set again, the number of possible changes decreases with every update. Without replay and without a limit on the number of changed weights, about 23{,}000 weights changed in the first of 50 updates and about 120 in the last one (Fig.~\ref{fig:acc}(b)). The accuracy fell behind that of the full update on the motion and digit data. With the 10\% limit, the number of changed weights decreases later, but the accuracy was better only on the digit data. Averaged over updates 41 to 50, it was 2.1, 4.2 and 0.6 points lower than that of the full update on the Wi-Fi, motion and digit data. On the first two datasets, it was less than half a point higher than that of the auxiliary only baseline. Devices that receive many updates will need an occasional full rewrite. We cannot state how often it is required, since hypothesis 6 remained inconclusive.

\subsubsection{Optional replay}
Hypotheses 8 to 10 were not supported in our first experiment with replay as an option. This experiment also offered a second measure against forgetting, namely a penalty on the distance to the weights of the first model. Based on the results, we selected the configuration with replay and the 10\% limit. Hypotheses 11 to 13 evaluate this configuration on new seeds, and hypotheses 14 to 16 repeat the evaluation on the larger network. Without replay, the accuracy of every method on all seen data, including that of the full update, decreased to between 64\% and 69\% in the experiments with the small networks.

\subsection{Partially Installed Updates}\label{sec:cuts}
\begin{table}[t]
\centering
\caption{Simulated accuracy (\%) for the new user when an installation stops after a given share of the weight changes. The new auxiliary parameters are active, and any weight may change.}
\label{tab:cuts}
\begin{tabular}{@{}lrrrrr@{}}
\toprule
Weights written & 0\% & 25\% & 50\% & 75\% & 100\%\\
\midrule
Wi-Fi & 86.6 & 88.9 & 90.0 & 90.9 & 91.5\\
Motion & 82.8 & 84.4 & 84.8 & 84.6 & 85.3\\
Digits & 85.4 & 94.0 & 95.7 & 96.6 & 97.0\\
\bottomrule
\end{tabular}
\end{table}

Table~\ref{tab:cuts} shows the accuracy when an installation stops before all weights are written. In general, the accuracy increases with the share of weights written. In most cases, the device can remain in operation until it receives the update again. Individual cases can be worse. In 7 of 360 updates, the accuracy was at some point more than 5 points below that of the previous model, and the largest decrease was 17 points. We did not measure the accuracy of these networks for the previous user.

\section{Evaluation on an ESP32}\label{sec:board}
We implemented the installer and the network on one ESP32 (revision 3.1, 240\,MHz) with a 4\,MB serial flash chip (ID \texttt{0x5e4016}). The experiments use the digit network with 52{,}608 weights and two series of 12 updates. In the first series, any weight may change. In the second series, the 10\% limit is applied.

\subsection{Interrupted Installations}
\begin{table}[t]
\centering
\caption{Interrupted installations on the ESP32. Bank changes were also triggered before all slots were in use.}
\label{tab:board}
\setlength{\tabcolsep}{4pt}
\begin{tabular}{@{}lrr@{}}
\toprule
 & Software & Cable pulled\\
\midrule
Updates installed & 918 & 809\\
Bank changes & 532 & 902\\
Interrupted writes (incomplete) & 2{,}513 (889) & unknown\\
Interrupted erases (incomplete) & 525 (244) & unknown\\
\textbf{Incorrect models or failed starts} & \textbf{0} & \textbf{0}\\
\bottomrule
\end{tabular}
\end{table}

The test program installs the updates repeatedly. To interrupt an operation, it sends a reset command to the flash chip after a random delay and then restarts the board. After each restart, we compare all weights with those of the server byte by byte and the accumulated auxiliary parameters by checksum. In a second experiment, we repeatedly disconnected the USB cable by hand for about 13 minutes.

As Table~\ref{tab:board} shows, we observed no incorrect model in either experiment. In the first experiment, many resets occurred shortly before or after the chip was busy, so the table lists the incomplete operations separately. If only these operations are considered and assumed to be independent, the 95\% upper bound on the failure rate is about 0.34\% per write and 1.2\% per erase. In the second experiment, a partially installed update was found after 17 of the 62 restarts. We did not count the cable disconnections separately, and some restarts may have been caused by the computer. It is also not known which of the interruptions occurred during a write or an erase.

\subsection{State of the Flash After an Interruption}
The experiments also revealed how the flash chip behaves after an interruption. In an early run, 14 of 769 incomplete writes (2\%) left bits that changed between consecutive reads. For erase operations, we had assumed that an interruption can only change bits from 0 to 1. However, in 318 of 570 interrupted erases, the block contained \emph{more} zeros than before. This indicates that the chip programs a block to zero before erasing it. In 54 cases (9\%), some bits were unstable, with up to 239 such bits in one block.

This observation affected the design of the installer. Our initial procedure for changing banks relied on the incorrect assumption. It had passed 4.8 million simulated updates and also the run on the board in which the additional zeros were observed. After the behavior of the chip had been included in the simulation, the procedure failed in 5 of 6 runs. The procedure described in Section~\ref{sec:installer} replaced it and passed 4.8 million simulated updates with 12.5 million interruptions on new seeds.

\subsection{Inference With the Updated Network}\label{sec:run}
\boardtext

\subsection{Installation Time}
Excluding the download, the installation of an update took 168\,ms with the 10\% limit and 185\,ms without it. Erasing, writing and verifying a second complete copy of the network took 218\,ms. In these measurements, the weights were not mapped into memory for inference. When they are mapped, as in Section~\ref{sec:run}, the ESP32 flash driver clears the complete cache after every write. In this case, the installation took 219\,ms with the 10\% limit and 242\,ms without it, and about 75\,ms more when the banks were changed. The second copy was not measured under this condition. We therefore do not claim that \ours{} reduces the installation time.

\section{Limitations}
Our hardware results were obtained with one board and one flash chip. Other chips may behave differently, and some datasheets describe programming only for erased bytes~\cite{winbond}. In addition, the supply voltage decreases slowly when a cable is disconnected, and this represents only one type of power loss.

We did not measure flash wear or energy consumption. A smaller number of erases does not necessarily extend the lifetime of the flash, because repeated programming may also wear the cells. Compared with updating only the auxiliary parameters, the larger download is also likely to require more energy.

The largest network in our experiments has 0.28 million weights, we tested only two types of architecture, and the experiments with replay end after at most 25 updates. We implemented DPU and rounding ourselves, and the original programs may perform differently. We compared the accuracy in simulation and executed only one small network on the board. We measured the installation time of the full update with a second copy in flash. A full update could also be installed block by block with one spare block. This would avoid the second copy but would still erase almost every weight block. We did not implement this variant.

\section{Conclusion}
In this paper, we presented \ours, a method that trains network updates for the bytes already stored in the NOR flash of a device. As a result, the main weights can be updated by clearing bits, and no weight block has to be erased. In combination with auxiliary parameters in blank flash and replay on the server, the accuracy was equal to that of a full update on the largest network within the measurement uncertainty. On the smaller networks, it was 0.8 to 1.1 points lower. The download was reduced to between 22\% and 45\% of that of a full update. Our comparison also showed that rounding a freely trained update leads to a similar accuracy if the auxiliary parameters are retrained afterwards, although the download is larger when all weights may change. On an ESP32, the installer recovered from all tested interruptions without an incorrect model.

The number of such updates is limited, because cleared bits cannot be set again. The method is suited to devices that receive a moderate number of updates between full rewrites and cannot store a second copy of the network, if the auxiliary parameters are a small share of it. Future work should determine when a full rewrite is worthwhile and how other flash chips behave after an interruption.

\section*{Acknowledgment}
The author used Claude (Anthropic) to search the literature, develop the method, write the simulation, firmware and analysis code, design and run experiments, make Figs. 1 and 2, and draft and edit the text of all sections. The author is responsible for the content.


\end{document}